\documentclass[10pt,twocolumn,letterpaper]{article}

\usepackage{cvpr}              

\usepackage{pifont}
\usepackage{xcolor}
\usepackage{booktabs}
\usepackage{array}
\usepackage{tabularx}
\usepackage{multirow}
\usepackage{amsmath}
\usepackage{amssymb}
\usepackage{wrapfig}
\usepackage{colortbl}

\definecolor{cvprblue}{rgb}{0.21,0.49,0.74}
\usepackage[pagebackref,breaklinks,colorlinks,allcolors=cvprblue]{hyperref}

\def\confName{CVPR}
\def\confYear{2027}

\title{Not All Features Need Fusion: Rethinking Physical Complementarity \\in RGB-T Object Detection}

\author{
    Duanni Meng$^{1}$ \
    Xinhui Huang$^{1}$ \
    Maoxun Yuan$^{1}$ \
    Xingxing Wei$^{1}$ \\
    $^{1}$Beihang University\\
    {\tt\small \{mengdn, xhhuanggvds, yuanmaoxun, xxwei\}@buaa.edu.cn}
}
\begin{document}
\maketitle
\begin{abstract}
RGB-T Object Detection has been extensively researched due to its broad applications, yet remains challenging under severe illumination variations. However, existing methods usually treat visible and infrared modalities as generic images without distinguishing distinct roles of underlying physical factors, resulting in illumination interference and insufficient cross-modal material complementarity. To address this, we propose \textbf{Phy-Adapter}, a physics-guided infrared-dominant fusion framework that selectively incorporates complementary visible material cues into a pretrained infrared foundation model. Specifically, a \textbf{Visible Spatial Prior (VSP)} module extracts illumination-balanced reflectance features while utilizing illumination as a spatial reliability prior to suppress low-light noise. Furthermore, a \textbf{Material-correlated Emissivity Refiner (MER)} separates temperature- and emissivity-related features through auxiliary thermal-radiation proxy reconstruction, and then selectively complements emissivity-related details with visible reflectance cues while preserving well-represented temperature information. Rather than emphasizing precise recovery of physical quantities, we integrate physical imaging principles to inspire the design of feature enhancement and cross-modal fusion pathways. Together, VSP and MER constitute a lightweight Phy-Adapter that preserves pretrained infrared knowledge while enabling targeted material complementation. Extensive experiments on FLIR, LLVIP, and RGBT-Tiny demonstrate the effectiveness of Phy-Adapter, particularly for tiny object detection.
\vspace{-0.5cm}
\end{abstract}

\section{Introduction}
Multimodal object detection has attracted increasing attention in safety-critical applications, such as autonomous driving \cite{atrey2010multimodal,sun2022drone} and around-the-clock surveillance \cite{jia2021llvip}, due to its potential for robust visual perception. Among various multimodal configurations, RGB-Thermal object detection has emerged as a promising approach by leveraging the complementary characteristics of visible (RGB) and thermal (T)  infrared (IR)  imagery. Specifically, RGB images provide rich texture and structural details under favorable illumination, while IR images capture thermal radiation from objects, enabling more reliable perception under low-light conditions. By integrating these heterogeneous sensing capabilities, RGB-T object detection \cite{yuan2025unirgb,liu2022target, yuan2022tsfa} offers enhanced adaptability to achieve robust visual perception.



\begin{figure}[t]
  \centering
  \includegraphics[width=\linewidth]{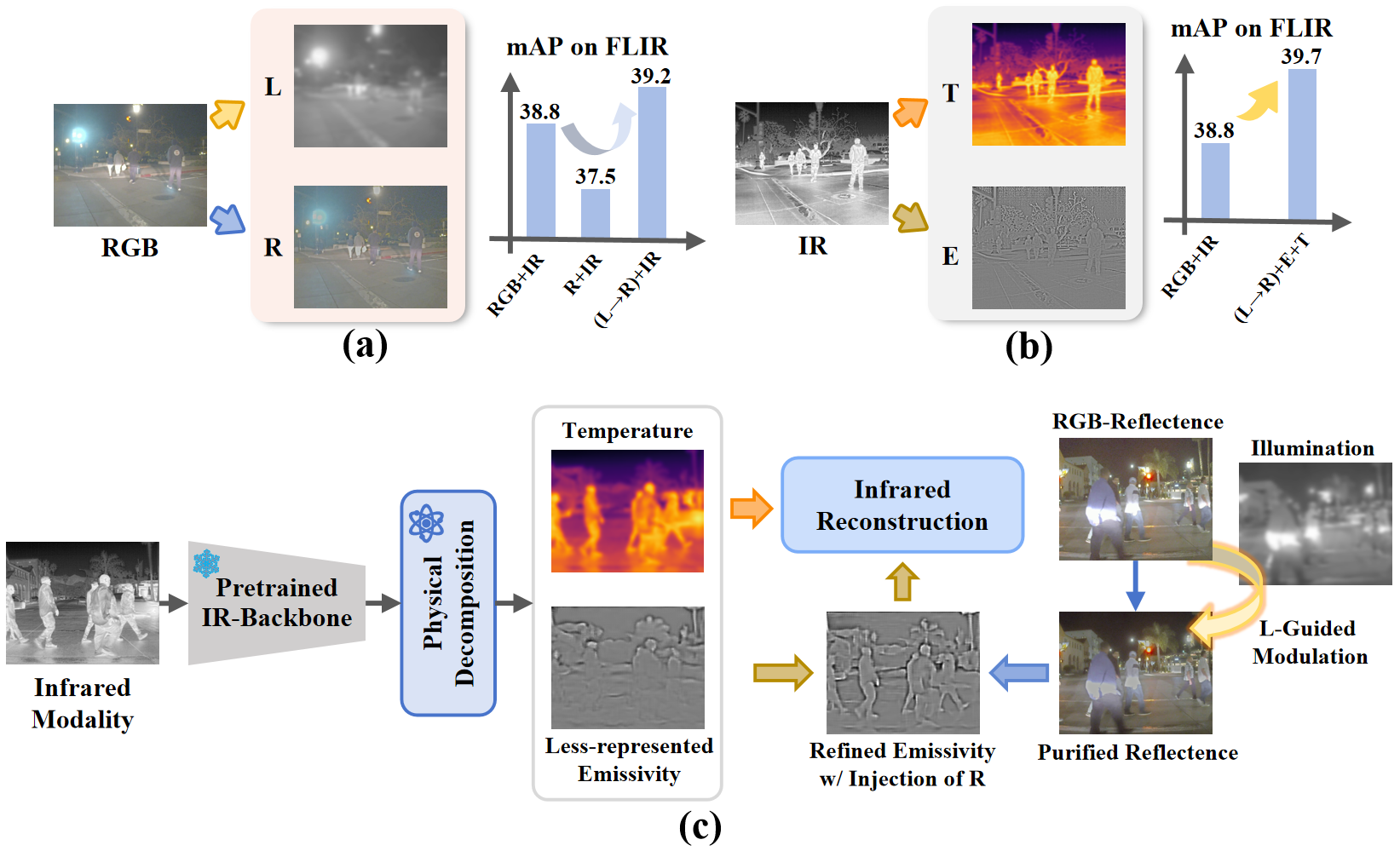}
  \caption{Motivation for physics-guided RGB-T fusion. (a) Illumination-guided reflectance purification improves detection performance. (b) Visible reflectance selectively complements infrared emissivity-related features. (c) Overview of our physics-guided feature decomposition and selective fusion paradigm.}
  \label{fig:intro}
\end{figure}

Recent years have witnessed substantial progress in RGB-T interaction and fusion strategies \cite{yuan2024improving, yan2025multimodal}. For instance, C$^2$Former \cite{yuan2024c2former} and ICAFusion \cite{shen2024icafusion} employ cross-attention to learn complementary representations, while RSDet \cite{zhao2025removal} and DyFCLT \cite{li2026dyfclt} further explore redundancy suppression through dynamic feature selection and fine-grained fusion in frequency sub-bands, respectively. Beyond the cross-modal fusion structure, recent studies have turned their attention to the perception of modality quality or reliability under varying imaging conditions. CMM \cite{kim2024causal} addresses modality bias through causal learning on RGB visibility; M$^2$D-LIF \cite{zhao2025rethinking} mitigates fusion feature degradation by enhancing mono-modal representation learning; and InfraNet \cite{feng2026infranet} introduces a quality-aware RGB branch into an infrared-centric framework. Meanwhile, pretrained foundation models have further advanced multimodal perception, such as UniRGB-IR \cite{yuan2025unirgb} and M-SpecGene \cite{zhou2025m}. Despite these advances, existing methods primarily focus on feature-level interaction and modality reliability, while overlooking the distinct physical factors underlying visible and thermal (T) infrared representations. Consequently, directly fusing physically entangled features may introduce irrelevant interference and hinder effective cross-modal complementation.  This raises a question: \textbf{\textit{Can explicit physical factor decoupling facilitate more effective cross-modal complementation for RGB-T object detection?}}

To investigate this question, we explore the roles of different physical factors in RGB-T object detection. Since visible and thermal infrared images are governed by distinct imaging mechanisms, their physical factors may contribute differently to cross-modal fusion. Thus, we conduct preliminary experiments as illustrated in Fig.~\ref{fig:intro} and obtain the following two key observations:
\noindent\ding{202} \textbf{Entangled visible physical factors introduce unreliable information into cross-modal fusion.} Compared with original RGB features, decoupled reflectance provides more discriminative structural cues. However, reflectance estimation may amplify noise in poorly illuminated regions, indicating the necessity of illumination-guided suppression for more reliable cross-modal fusion.
\noindent\ding{203} \textbf{Infrared physical factors exhibit heterogeneous cross-modal complementarity.}
Compared with directly fusing entire infrared features or refining temperature-related representations, selectively incorporating visible reflectance into emissivity-related features achieves better detection performance. This suggests that effective multimodal fusion should preserve temperature-related information while selectively complementing material-related representations.

Motivated by these observations, we propose \textbf{Phy-Adapter}, a \textbf{phy}sics-guided \textbf{adapter}-based fusion framework for RGB-T object detection that enables explicit physical factor decoupling and targeted cross-modal complementation. Specifically, Phy-Adapter employs a pretrained infrared foundation model as the primary backbone, with a lightweight visible adapter to provide complementary material-related information. First, we introduce a \textbf{V}isible \textbf{S}patial \textbf{P}rior (\textbf{VSP}) module that separates reflectance from illumination based on Retinex theory and utilizes illumination-guided spatial priors to suppress unreliable responses, yielding purified reflectance features. Building upon these features, we develop a \textbf{M}aterial-correlated \textbf{E}missivity \textbf{R}efiner (\textbf{MER}) that explicitly decouples temperature-related and emissivity-related representations, selectively enriching the latter with visible reflectance cues through cross-modal attention while preserving temperature-related information. The refined physical representations are then recombined to enhance infrared features for object detection. By exploiting the distinct roles of physical factors, Phy-Adapter achieves more effective cross-modal complementation than conventional feature fusion. Our main contributions are summarized as follows:

\ding{202} We investigate the complementary relationship between visible and infrared modalities from the perspective of physical imaging factors,  revealing the material-level complementarity between RGB-reflectance and IR-emissivity, and pioneer in physics-guided fusion paradigm for RGB-T object detection task.

\ding{203} We propose Phy-Adapter, a novel physics-guided fusion framework based on infrared foundation model, that suppresses illumination interference and selectively enhances infrared representations through a Visible Spatial Prior module and Material-Correlated Emissivity Refiner.

\ding{204} Extensive experiments on FLIR, LLVIP, and RGBT-Tiny datasets demonstrate the effectiveness of Phy-Adapter to improve detection by physically interpretable fusion.

\section{Related Work}
\subsection{RGB-T Object Detection}
With increasing attention to cross-modal complementarity, feature-level fusion has become the dominant paradigm for RGB-T object detection. Early studies mainly focused on designing feature interaction and fusion mechanisms. Zhang \etal\ \cite{zhang2019weakly} utilized weighted-based method for adaptive cross-modal fusion, while C$^2$Former \cite{yuan2024c2former} and DAMSDet \cite{guo2024damsdet} enhanced feature interaction through cross-attention and adaptive aggregation, respectively. To improve performance under varying illumination, MBNet \cite{zhou2020improving} and Kim \etal\ \cite{kim2024causal} further explored illumination-aware feature selection and causal learning, respectively, while M$^{2}$D-LIF \cite{zhao2025rethinking} enhanced uni-modality representations through distillation and illumination-aware fusion. More recent studies investigate fine-grained and quality-aware fusion, including frequency-domain fusion in WaveMamba \cite{zhu2025wavemamba} and infrared-centric detection with quality-aware RGB guidance in InfraNet \cite{feng2026infranet}. Besides, CMX \cite{zhang2023cmx} employed cross-modal rectification and feature fusion for semantic segmentation. Despite these advances, existing methods primarily focus on fusion structures and evaluate modality reliability from perspective of visual features, overlooking the distinct roles of underlying physical factors. In this paper, we leverage physical imaging principles to guide refinement of modality-specific representations and cross-modal information flow for improved target detection.

\subsection{Physics-Guided Visual Representation}
Physical imaging principles have been integrated into visual representation learning for feature extraction and image reconstruction. For visible images, Retinex-based methods \cite{wei2018deep,li2018structure,xu2020star} decomposed appearance into illumination and reflectance to reduce illumination interference. For infrared images, PID \cite{mao2026pid} introduced physical constraints into RGB-to-IR image generation, while TherNet \cite{chen2025thernet} incorporated thermal imaging effects and material information into semantic segmentation. Recent studies further explore cross-spectral physical relationships. VT-Intrinsic \cite{yuan2026vt} exploited relative radiometric relation between visible and infrared image for visible reflectance and shading decomposition. In parallel, PhyFusion \cite{jiang2026phyfusion} leveraged complementarity between emissivity and reflectance for infrared-visible image fusion. Besides, studies on spectral reflectance and emissivity \cite{cheng2018there,gao2018emissivity} also provided a physical basis for cross-spectral material characterization. However, existing physics-guided methods primarily focus on image-level tasks, while our work explicitly exploits physical principles to guide modality-specific representation learning and cross-modal information flow for RGB-T object detection.

\subsection{Vision Foundation Models and Adapters}
Vision foundation models have demonstrated strong representational capabilities, motivating their adaptation to multimodal perception. Recent infrared foundation models further advanced thermal-centric representation learning. InfMAE \cite{liu2024infmae} learns infrared representations through masked image modeling, whereas AnyThermal \cite{maheshwarianythermal} transfers knowledge from visual foundation models to a thermal encoder for diverse downstream tasks. M-SpecGene \cite{zhou2025m} explores generalized multispectral representations via self-supervised pretraining. To efficiently adapt pretrained models to downstream tasks, adapter-based methods introduce lightweight trainable modules while preserving pretrained knowledge. ViT-Adapter \cite{chen2022vision} incorporates task-specific spatial priors into Vision Transformers for dense prediction. For RGB-T representations, UniRGB-IR \cite{yuan2025unirgb} introduces a lightweight adapter to inject multimodal features into a pretrained RGB-based foundation model. However, existing multimodal adapters mainly focus on generic feature interaction while physics-inspired representation refinement is under explored. Accordingly, we introduce an infrared-dominant framework with a physics-guided fusion adapter that selectively injects material-related structural cues into a pretrained infrared foundation model.

\begin{figure*}[t]
\centering
\includegraphics[width=\linewidth]{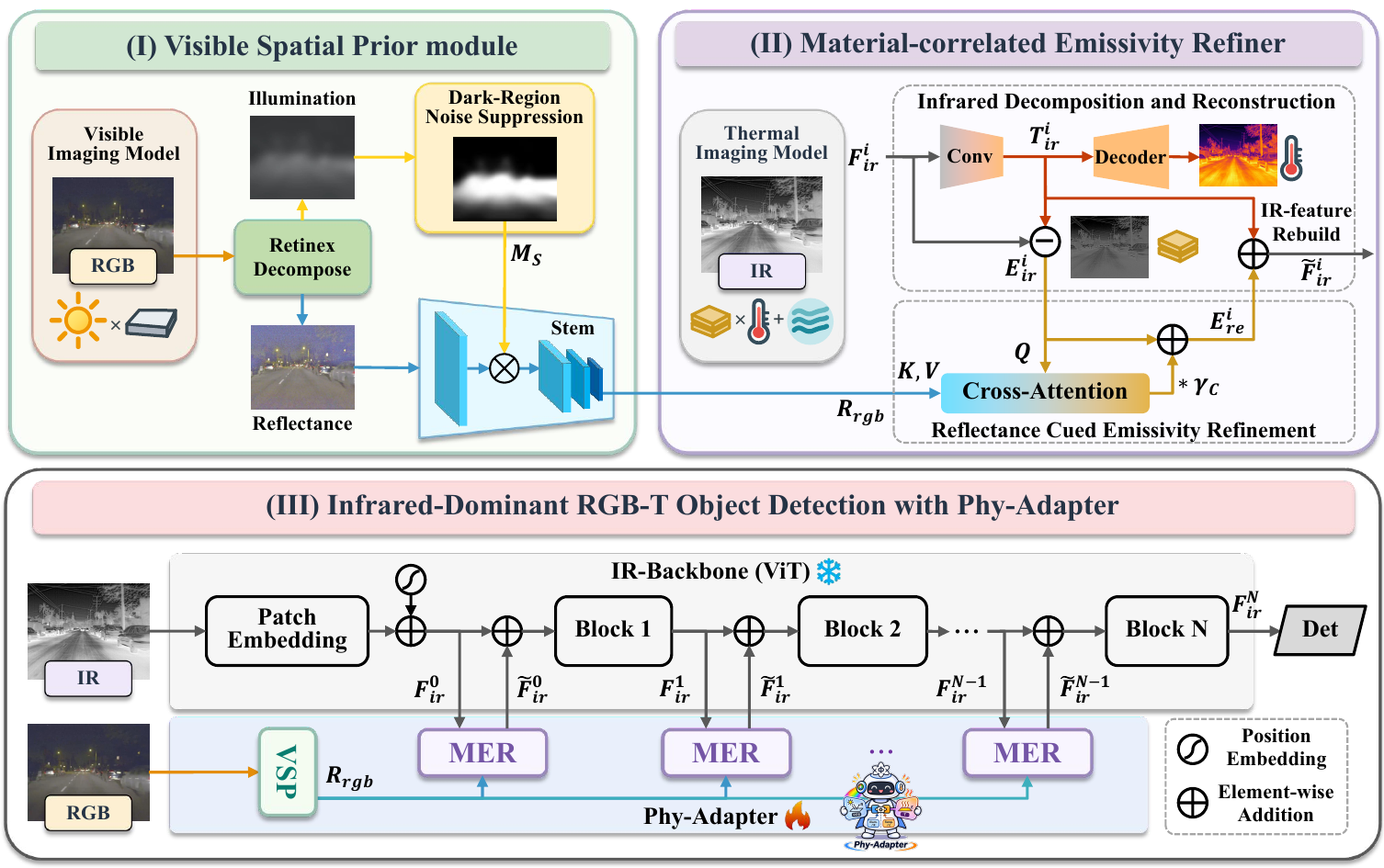} 
\caption{Overview of our proposed Phy-Adapter and details of its components. (I) The Visible Spatial Prior (VSP) extracts reliable reflectance features through illumination-guided noise suppression. (II) The Material-correlated Emissivity Refiner (MER) separates temperature- and emissivity-related representations and selectively complements the latter with visible reflectance cues. (III) VSP and MER form a lightweight adapter that progressively refines features within a frozen infrared ViT backbone for RGB-T object detection.}
\label{fig:Phy-Adapter}
\end{figure*}

\section{Method}
In this section, we introduce Phy-Adapter and its underlying physics-guided designs. As illustrated in Fig.~\ref{fig:Phy-Adapter}, Phy-Adapter adopts a similar architecture to ViT-Adapter \cite{chen2022vision} of three parts: vision transformer (ViT) backbone, Visible Spatial Prior (VSP) module and Material-correlated Emissivity Refiner (MER) modules. Specifically, ViT is utilized as a pretrained infrared foundation model frozen during training, directly processing IR images through patch embedding and transformer layers (typically as $N=4$ blocks) to extract $D$-dimensional hierarchical features. To complement pure visible material details important to RGB-T object detection, VSP explicitly extracts multi-scale reflectance features (at 1/8, 1/16 and 1/32 resolutions) from regions with reliable illumination conditions. At each stage of interaction, MER separates temperature features from emissivity residuals and selectively injects visible reflectance cues according to cross-spectral material correlations. The refined emissivity features are then recombined with temperature to rebuild infrared representations for subsequent ViT stages. In this way, Phy-Adapter explicitly exploits the distinct properties of physical factors to achieve more discriminative and interpretable fusion representations for infrared-dominant RGB-T object detection.

\subsection{Preliminaries}
\label{sec:preliminaries}
Before introducing our method, we present the fundamental physical mechanisms of visible and infrared imaging.

\noindent\textbf{Visible Imaging Model.}
According to the classic Retinex theory of human color perception \cite{land1971lightness,land1977retinex,wei2018deep} , a visible image $I$ can be decomposed into the element-wise multiplication of reflectance $R$ and incident illumination $L$:
\begin{equation}
    I_v^c(x) = R^c(x) \circ L(x),
    \quad c \in \{r,g,b\},
    \label{eq:visible_model}
\end{equation}
where $x$ denotes the spatial position, $R^c$ describes the material-related reflectance of each color channel, and $L$ denotes the spatially varying lightness. Reflectance characterizes intrinsic material properties, which vary with wavelength and are independent of illumination, whereas illumination introduces variations associated with lighting conditions, determining the visibility and reliability of local visual information. Therefore, we explicitly decouple $R$ and $L$ and  utilize $R$ to complement infrared structural details with $L$ modulating its local contribution, thereby reducing interference induced by illumination during fusion.

\noindent\textbf{Infrared Imaging Model.}
Unlike visible, infrared imaging primarily captures thermal radiation emitted by object surfaces, along with reflected environmental radiation \cite{vollmer2020infrared}:
\begin{equation}
I_t(x) = E_\lambda(x) \circ \mathcal{B}(T(x))
+ I_{\mathrm{env}}(x),
\label{eq:thermal_model}
\end{equation}
\begin{equation}
I_{\mathrm{env}}(x) =
[1-E_\lambda(x)] \circ L_{\mathrm{env}}(x).
\label{eq:environmental_radiation}
\end{equation}
where $E_\lambda(x)$ denotes material emissivity that fluctuates with wavelength, $\mathcal{B}(T(x))$ represents blackbody radiation  determined by surface temperature by Planck's law, and $L_{\mathrm{env}}(x)$ accounts for incident environmental irradiance, which is weighted by $1-E_\lambda(x)$ according to Kirchhoff's law under the hypothesis of an opaque object surface \cite{jiang2026phyfusion}. This formulation reveals the multiplication coupling between emissivity and thermal radiation, while environmental reflection introduces additional interference irrelevant to inherent object properties. Motivated by physical principles, we explicitly decouple material-related emissivity $E_\lambda(x)$ and temperature-dependent radiation $\mathcal{B}(T(x))$ representations while neglecting the relatively minor influence of environmental radiation $I_{env}$.


\noindent\textbf{Cross-Spectral Material Correlation.}
According to the law of conservation of energy and Kirchhoff's law, the emissivity and reflectance of opaque materials exhibit a complementary relationship at the same wavelength \cite{joulain2005surface}:
\begin{equation}
\varepsilon_\lambda + \rho_\lambda = 1,
\label{eq:kirchhoff}
\end{equation}
where $\varepsilon_\lambda$ and $\rho_\lambda$ denote spectral emissivity and reflectance. Although this equality cannot be directly extended to cross-spectral settings, previous studies have explored the correlation between visible reflectance and infrared emissivity \cite{cheng2018there,gao2018emissivity,yuan2026vt}. Through comparison across common non-metallic materials \cite{chen2020colored}, we find that visible reflectance spans a much broader range (0.05-0.85) than infrared emissivity (typically 0.90-0.98 in LWIR), suggesting its potential to reveal material details when infrared emissivity offers limited discrimination as shown in Fig.~\ref{fig:intro}(b). Accordingly, we specifically exploit structural cues from visible reflectance to complement infrared material representations.

\subsection{Visible Spatial Prior}
\label{sec:vsp}
To exploit rich material-related object details from visible imagery while mitigating interference induced by environmental illumination variations, we introduce a visible spatial prior (VSP) module, including illumination-reflectance decomposition and illumination-purified reflectance feature pyramid as illustrated in Fig.~\ref{fig:Phy-Adapter}(I). Following Retinex theory, we first separate spatial illumination from material-related reflectance to balance the uneven luminance distribution while preserving intrinsic material properties. Furthermore, during reflectance feature extraction, the estimated illumination map serves as a spatial reliability prior to suppress amplified noise in low-light regions.

Specifically, we extract the luminance component $Y(x)$ in YCbCr color space \cite{bt2011studio} and then estimate a smooth illumination field as $L(x)$ through Gaussian filtering:
\begin{equation}
\begin{aligned}
Y(x) = 0.299\ &*\ I_v^r(x)+0.587*I_v^g(x)+0.114*I_v^b(x),\\
&L(x) = Smooth_{\mathcal{G}}(Y(x)),
\end{aligned}
\label{eq:illumination_estimation}
\end{equation}

Following visible model in Eq.~\eqref{eq:visible_model}, reflectance of each color channel $R^c(x)$ is estimated by pixel-wise division:
\begin{equation}
R^c(x)\approx I_v^c(x)\ / \ [L(x)+\epsilon],
\label{eq:reflectance_extraction}
\end{equation}
where $\epsilon$ ensures numerical stability. The approximated reflectance $R(x)$ mitigates illumination variations while retaining material-related color and structural details.

However, low-light imaging often suffers from amplified sensor noise and artifacts which decrease the reliability of visible information \cite{cai2023retinexformer}. Therefore, we leverage $L(x)$ to construct a spatial prior that suppresses unreliable responses in underexposed regions, to prevent such interference from further contaminating cross-modal fusion. Specifically, a convolutional stem from ResNet \cite{he2016deep} first extracts reflectance features to 1/4 resolution, which are then modulated by illumination-guided spatial mask $M_s(x)$:
\begin{equation}
\begin{aligned}
R_{rgb(1/4)}&=\operatorname{Stem}[R(x)]\circ M_s(x),\\
M&_s(x)=\phi_\theta(L(x)),
\end{aligned}
\label{eq:visible_spatial_prior}
\end{equation}
where $\phi_\theta(\cdot)$ is a smooth function that assigns lower weights to poorly illuminated regions (below predefined threshold $\theta$) while preserving well-illuminated features. The purified reflectance features are subsequently encoded into a multi-scale feature pyramid $R_{rgb}=\{{R_{rgb(1/8)},R_{rgb(1/16)},R_{rgb(1/32)}}\}$, providing reliable material cues for subsequent emissivity refinement.

\subsection{Material-correlated Emissivity Refiner}
\label{sec:mer}
Building upon the purified RGB-reflectance feature pyramid, we design MER to refine infrared emissivity-related representations according to the cross-spectral material correlation discussed in Sec.\ref{sec:preliminaries}. As shown in Fig.~\ref{fig:Phy-Adapter}(II), we explicitly decompose emissivity and temperature-dependent radiation features based on physics and then reconstruct enhanced infrared features after selectively refining the emissivity component with RGB-reflectance features, thereby preserving well-represented temperature distribution while enriching less-represented emissivity details in the pretrained infrared backbone as shown in Fig.~\ref{fig:intro}(b).

Specifically, given input infrared ViT feature $F_{ir}^i$ at the $i$-th interaction stage, we first extract temperature-related feature $T_{ir}^i$ through a convolutional block and then obtain emissivity residual $E_{ir}^i$ by subtracting from the original $F_{ir}^i$:
\begin{equation}
T_{ir}^i=Conv_i(F_{ir}^i), \
E_{ir}^i=F_{ir}^i-T_{ir}^i.
\label{eq:thermal_material_decoupling}
\end{equation}

To encourage physics-guided feature decomposition, we adopt a lightweight decoder to explicitly reconstruct temperature-related radiation distribution, supervised by a reconstruction constraint:
\begin{equation}
\mathcal{L}_T^i=\|Decoder_i(T_{ir}^i)-I_T(x)\|_1,
\label{eq:temperature_loss}
\end{equation}
where $I_T(x)$ denotes a temperature-related radiation proxy estimated by smoothing the original infrared image $I_t(x)$. In this way, we preserve the stable temperature representations while separating the emissivity feature $E_{ir}^i$ which is then refined by cues from visible reflectance features.

Instead of directly fusing RGB-T features with entangled physical factors in conventional methods, we precisely interact material-related representations to complement structural details in infrared emissivity features. Specifically, we employ multi-scale deformable cross-attention~\cite{zhu2020deformable}, with the emissivity feature $E_{ir}^i$ as query and the multi-scale reflectance features $R_{rgb}$ as key and value:
\begin{equation}
\begin{aligned}
A_i=\operatorname{MSDeformAttn}&[
\operatorname{LN}(E_{ir}^i),
\operatorname{LN}(R_{rgb})],\\
E_{re}^i=E_{ir}^i+&\boldsymbol{\gamma}_C\odot A_i,
\end{aligned}
\label{eq:material_guided_attention}
\end{equation}
where $\operatorname{MSDeformAttn}(\cdot)$ is the deformable cross-attention, $\operatorname{LN}(\cdot)$ is LayerNorm ~\cite{ba2016layer} and $\boldsymbol{\gamma}_C$ is a learnable channel-wise scaling vector that controls the selective injection of complementary cues into emissivity features.

Finally, the detail-enhanced infrared representations are obtained by recomposing the refined emissivity and preserved temperature through the residual addition:
\begin{equation}
\begin{aligned}
\tilde{F}_{ir}^i=E_{re}^i+T_{ir}^i,
\end{aligned}
\label{eq:infrared_reconstruction}
\end{equation}

The recomposed features $\tilde{F}_{ir}^i$ are subsequently fed into the next ViT stage, preserving primary infrared information while selectively supplementing material structural details.

\subsection{Why Adopt Infrared-Centric Fusion?}
Conventional RGB-T detectors typically adopt symmetric two-stream framework for cross-modal feature interaction, which introduce redundant information and overlook the representation capabilities of pretrained infrared foundation models. Therefore, we adopt an infrared-centric architecture with a lightweight visible adapter to achieve effective cross-modal complementation from two aspects:

\ding{202} \textbf{Pretrained thermal representation preservation.}
\setlength{\columnsep}{7pt} 
\begin{wrapfigure}{r}{0.47\columnwidth}
\centering
\includegraphics[width=\linewidth]{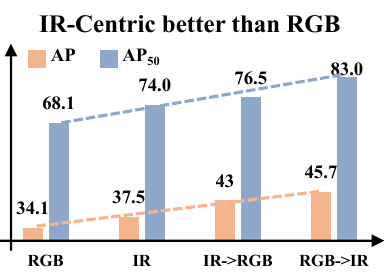}
\caption{Performance of modality utilization strategies with ViT-Adapter on FLIR.}
\label{fig:IR-centric}
\vspace{-0.25cm}
\end{wrapfigure}
Recent infrared foundation models have demonstrated strong thermal representation capabilities. In Fig.~\ref{fig:IR-centric}, IR-only and RGB-to-IR fusion outperform their RGB-centric counterparts, highlighting the dominance of infrared modality. Instead of jointly optimizing two independent backbones, Phy-Adapter employs a frozen infrared backbone to preserve pretrained knowledge while incorporating complementary visible information through lightweight adaptation. This design enables effective multimodal interaction without modifying the pretrained backbone parameters.

\ding{203} \textbf{Selective material complementation.} Due to the distinct physical imaging mechanisms, visible reflectance provides material-related structural cues complementary to infrared representations. Instead of indiscriminately fusing RGB-T features, Phy-Adapter selectively injects reflectance information into emissivity-related representations while preserving temperature-related features. This achieves cross-modal complementarity and reduces unnecessary interference with pre-trained infrared representations.


\begin{figure}[t]
  \centering
  \includegraphics[width=\linewidth]{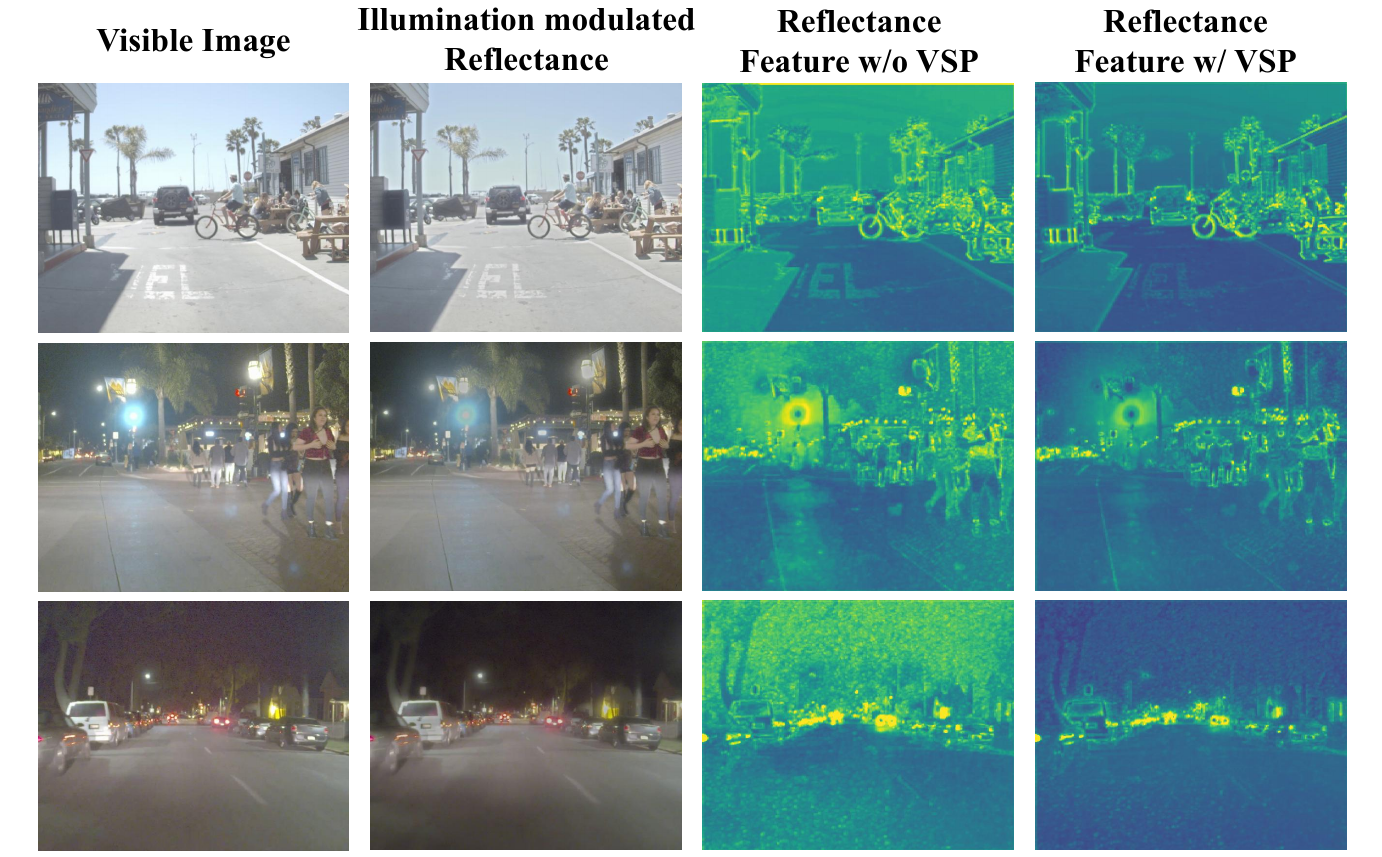}
  \vspace{-0.2cm}
  \caption{Visualization of purified reflectance feature in VSP.}
  \vspace{-0.5cm}
  \label{fig:vsp-effect}
\end{figure}


\begin{table*}[!h]
\centering
\caption{Comparison with other state-of-the-art methods on the FLIR and LLVIP datasets. Detection results are evaluated by $mAP$(\%), $mAP_{50}$(\%), and $mAP_{75}$(\%). The best results are highlighted in \underline{\textbf{bold}} and the second-best results are \underline{underlined}. ``--'' indicates that the corresponding results are not provided.}
\label{tab:flir_llvip_comparison}
\renewcommand{\arraystretch}{1.0}
\setlength{\tabcolsep}{4pt}
\setlength{\extrarowheight}{2pt}

\begin{minipage}{\textwidth}
\small
\begin{tabularx}{\textwidth}{
l|
>{\centering\arraybackslash}p{1.5cm}|
>{\centering\arraybackslash}X
>{\centering\arraybackslash}X
>{\centering\arraybackslash}X|
>{\centering\arraybackslash}X
>{\centering\arraybackslash}X
>{\centering\arraybackslash}X
}
\toprule
\multirow{2}{*}{\textbf{Method}}
& \multirow{2}{*}{\textbf{Modality}}
& \multicolumn{3}{c|}{\textbf{FLIR-Align}}
& \multicolumn{3}{c}{\textbf{LLVIP}} \\
\cline{3-8}
& & $mAP$ & $mAP_{50}$ & $mAP_{75}$
  & $mAP$ & $mAP_{50}$ & $mAP_{75}$ \\
\midrule

SSD (ECCV'16) \cite{liu2016ssd}
& \multirow{5}{*}{IR}
& 24.6 & 57.0 & 18.0 & 53.5 & 90.2 & 57.9 \\
RetinaNet (ICCV'17) \cite{lin2017focal}
& & 31.5 & 66.1 & 25.3 & 55.1 & 94.8 & 57.6 \\
Faster R-CNN (NeurIPS'15) \cite{ren2015faster}
& & 37.6 & 75.8 & 31.6 & 54.5 & 94.6 & 57.6 \\
Cascade R-CNN (ViT-B) (CVPR'18) \cite{cai2018cascade}
& & 41.9 & 78.6 & 37.3 & 60.4 & 94.9 & 67.5 \\
DDQ-DETR (CVPR'23) \cite{zhang2023ddq}
& & 37.1 & 73.9 & 32.2 & 58.6 & 93.9 & 64.6 \\
\midrule

SSD (ECCV'16)
& \multirow{5}{*}{RGB}
& 18.8 & 46.3 & 13.1 & 39.8 & 82.6 & 31.8 \\
RetinaNet (ICCV'17)
& & 21.9 & 51.2 & 15.2 & 42.8 & 88.0 & 34.4 \\
Faster R-CNN (NeurIPS'15)
& & 27.7 & 62.2 & 21.2 & 45.1 & 87.0 & 41.2 \\
Cascade R-CNN (ViT-B) (CVPR'18)
& & 33.3 & 69.3 & 26.2 & 51.7 & 90.3 & 54.7 \\
DDQ-DETR (CVPR'23)
& & 30.9 & 64.9 & 24.5 & 46.7 & 86.1 & 45.8 \\
\midrule

GAFF (WACV'21) \cite{zhang2021gaff}
& \multirow{7}{*}{RGB+IR}
& 37.4 & 74.6 & 31.3 & 55.8 & 94.0 & 60.2 \\
ProbEn (ECCV'22) \cite{zhang2022proben}
& & 37.9 & 75.5 & 31.8 & 51.5 & 93.4 & 50.2 \\
CSSA (CVPRW'23) \cite{cao2023cssa}
& & 41.3 & 79.2 & 37.4 & 59.2 & 94.3 & 66.6 \\
UniRGB-IR (ACM MM'25)
& & \underline{44.1} & 81.4 & \underline{40.2}
& 63.2 & \underline{96.1} & \underline{72.2} \\
CrossModalNet (ESWA'26) \cite{Li2026CrossModalNet}
& & 43.3 & 81.7 & 39.1
& \underline{64.7} & \underline{\textbf{97.7}}
& \underline{\textbf{73.5}} \\
RSDet (TITS'26) \cite{zhao2025removal}
& & 43.8 & \underline{83.9} & 40.1
& 61.3 & 95.8 & 70.4 \\

\cline{1-1}\cline{3-8}
\rowcolor{black!10}
\textbf{Ours}
& & \underline{\textbf{47.6}}
& \underline{\textbf{84.3}}
& \underline{\textbf{46.2}}
& \underline{\textbf{64.7}}
& 95.5 & 66.2 \\
\bottomrule
\end{tabularx}
\end{minipage}
\end{table*}

\section{Experiment}
\subsection{Datasets and Evaluation Metrics}


\noindent\textbf{Datasets.}
Our proposed Phy-Adapter is evaluated on the following RGB-T object detection benchmarks.
\textbf{FLIR}~\cite{zhang2020multispectral} is a widely-used challenging RGB-T detection dataset covering daytime and nighttime driving scenarios. We adopt its aligned version, which comprises 4,129 training and 1,013 testing RGB-T image pairs.
\textbf{LLVIP}~\cite{jia2021llvip} is designed for detection under low-light conditions. It contains 15,488 aligned RGB-T image pairs, with 12,025 for training and 3,463 for testing.
\textbf{RGBT-Tiny}~\cite{ying2025rgbttiny} is a large-scale benchmark for RGB-T tiny object detection, primarily collected from UAV-based remote sensing. It consists of approximately 93K frames and 1.2M annotated instances across seven object categories and eight scene types, with over 81\% of objects smaller than $16\times16$ pixels.

\noindent\textbf{Evaluation Metrics.}
We adopt the standard COCO evaluation protocol, reporting average precision (AP) at IoU thresholds of 0.50:0.95, 0.50, and 0.75, denoted as $\mathrm{AP}$, $\mathrm{AP}_{50}$, and $\mathrm{AP}_{75}$, respectively. For RGBT-Tiny, we follow its scale-specific evaluation protocol and report SAFit-based AP~\cite{ying2025rgbttiny} across finely divided object size ranges, which combines IoU and normalized Wasserstein distance to better evaluate tiny objects.

\subsection{Implementation Details}
All experiments are conducted on NVIDIA GeForce RTX 4090D GPUs. We adopt RT-DETR \cite{zhao2024detrs} as the detection framework and employ the pretrained AnyThermal~\cite{maheshwarianythermal} with a ViT-B/14 backbone as the infrared feature extractor, whose parameters remain frozen throughout training. For the visible branch, VSP extracts reflectance features at three scales to construct a multi-scale feature pyramid. Four MER modules are inserted at intervals of three Transformer blocks to enable progressive cross-modal interaction with the infrared backbone. During training, synchronized random augmentations are applied to paired RGB and infrared images to maintain spatial alignment. We employ the AdamW optimizer with a weight decay of $10^{-4}$. For FLIR, RGBT-Tiny, and LLVIP, the models are trained for 50, 20, and 20 epochs, with initial learning rates of $3\times10^{-4}$, $4\times10^{-4}$, and $8\times10^{-4}$, respectively.

\subsection{Ablation Study}
\noindent\textbf{Ablation on Each Component.}
To evaluate the effectiveness of Phy-Adapter, we conduct ablation studies on the VSP and MER modules, with results reported in Table~\ref{tab:module_ablation}. The baseline employs a CNN to extract multi-scale RGB features and injects them into the infrared backbone through weighted addition. Applying either VSP or MER individually improves detection performance across all metrics. Specifically, VSP improves AP by 0.8 and AP$_s$ by 1.0 without introducing additional parameters, demonstrating the benefit of illumination-guided reflectance purification for small object perception. MER further enhances AP by 2.8 and AP$_l$ by 5.2, suggesting that selective material complementation improves infrared representations across object scales. The best performance is achieved by combining both modules, yielding 47.6 AP and 46.2 AP$_{75}$, improvements of 3.5 and 6.1 points over the baseline, respectively. These results demonstrate the complementary effectiveness of VSP and MER in physics-guided RGB-T fusion.

\begin{table}[!t]
\centering
\caption{Ablation of VSP and MER modules on FLIR dataset.}
\label{tab:module_ablation}
\renewcommand{\arraystretch}{1.2}
\setlength{\tabcolsep}{3pt}

\resizebox{\columnwidth}{!}{%
\begin{tabular}{cc|cccccc|cc}
\toprule
\multicolumn{2}{c|}{\textbf{Modules}}
& \multicolumn{6}{c|}{\textbf{FLIR-Align}}
& \multirow[c]{2.5}{*}{\textbf{\shortstack{Params\\(M)}}}\\
\cmidrule(lr){1-2}
\cmidrule(lr){3-8}
\textbf{VSP} & \textbf{MER}
& AP & AP$_{50}$ & AP$_{75}$
& AP$_s$ & AP$_m$ & AP$_l$
& & \\
\midrule
& &
44.1 & 81.6 & 40.1 & 30.9 & 50.8 & 59.0
& 111.23 \\
\ding{51} & &
44.9 & 82.2 & 41.7 & \textbf{31.9} & 51.2 & 59.3
& 111.23 \\
& \ding{51} &
46.9 & 83.8 & 44.2 & 34.5 & 52.4 & \textbf{64.2}
& 115.43 \\
\ding{51} & \ding{51} &
\textbf{47.6} & \textbf{84.3} & \textbf{46.2}
& \textbf{35.1} & \textbf{53.4} & \textbf{64.5}
& 115.43 \\
\bottomrule
\end{tabular}%
}
\end{table}

\begin{table}[!t]
\centering
\caption{Color spaces ablation of visible decomposition in VSP.}
\label{tab:color_space}
\small
\renewcommand{\arraystretch}{1.2}
\setlength{\tabcolsep}{3pt}

\begin{tabularx}{\columnwidth}{
@{}c|*{6}{>{\centering\arraybackslash}X}@{}
}
\toprule
\multirow{2.3}{*}{\textbf{Color Space}}
& \multicolumn{6}{c}{\textbf{FLIR-Align}} \\
\cmidrule{2-7}
& AP & AP$_{50}$ & AP$_{75}$ & AP$_s$ & AP$_m$ & AP$_l$ \\
\midrule
Lab   & 46.6 & 83.8 & 44.2 & 34.8 & 52.1 & 63.0 \\
HLS   & 46.6 & 83.6 & 43.0 & 34.5 & 52.4 & 62.4 \\
HSV   & 47.2 & \textbf{84.4} & 45.0 & 34.4 & 53.3 & 62.5 \\
\rowcolor{black!10} YCbCr & \textbf{47.6} & 84.3 & \textbf{46.2}
      & \textbf{35.1} & \textbf{53.4} & \textbf{64.5} \\
\bottomrule
\end{tabularx}
\vspace{-0.1cm}
\end{table}

\begin{table}[!t]
\centering
\caption{Performance gains on different IR-foundation models.}
\label{tab:base_models}
\renewcommand{\arraystretch}{1.2}
\setlength{\tabcolsep}{2.1pt}

\resizebox{\columnwidth}{!}{%
\begin{tabular}{c|cccccc}
\toprule
\multirow[c]{2.3}{*}{\textbf{Method}}
& \multicolumn{6}{c}{\textbf{FLIR-Align}} \\
\cmidrule{2-7}
& AP & AP$_{50}$ & AP$_{75}$ & AP$_s$ & AP$_m$ & AP$_l$ \\
\midrule
InfMAE &38.2
&70.3
&35.6
&28.4
&43.5
&46.1
\\
InfMAE + Phy-Adapter & 39.8
&72.9
&37.0
&29.3
&45.4
&47.6 \\
AnyThermal & 44.1 & 81.6 & 40.1 & 30.9 & 50.8 & 59.0 \\
\rowcolor{black!10} AnyThermal + Phy-Adapter
& \textbf{47.6} & \textbf{84.3} & \textbf{46.2}
& \textbf{35.1} & \textbf{53.4} & \textbf{64.5} \\
\bottomrule
\end{tabular}
}
\vspace{-0.5cm}
\end{table}

\noindent\textbf{Ablation on Color Spaces.}
To investigate the effect of color spaces on illumination-reflectance decomposition in VSP, we conduct ablation experiments using different color spaces on FLIR. As shown in Table~\ref{tab:color_space}, YCbCr achieves the best overall performance, reaching 47.6 AP and 46.2 AP$_{75}$. This improvement may be attributed to the explicit separation of luminance and chrominance in YCbCr, which facilitates reliable illumination estimation while preserving material-related color information for reflectance extraction. These results demonstrate the effectiveness of YCbCr color space in facilitating illumination-balanced reflectance extraction and improving detection performance in our VSP.

\noindent\textbf{Ablation on Infrared Foundation Models.}
To evaluate the adaptability of Phy-Adapter to different pretrained infrared backbones, we conduct experiments using ViT-based infrared foundation models of InfMAE~\cite{liu2024infmae} and AnyThermal~\cite{maheshwarianythermal}. As shown in Table~\ref{tab:base_models}, incorporating Phy-Adapter consistently improves all detection metrics for both models. Specifically, Phy-Adapter improves AP by 1.6 points on InfMAE and 3.5 points on AnyThermal. Notably, the latter achieves gains of 6.1 AP$_{75}$ and 4.2 AP$_s$, demonstrating improved localization accuracy and small object detection. Although the absolute detection performance remains closely related to the inherent representation capabilities of the pretrained backbone, our Phy-Adapter achieves consistent improvements through physics-guided cross-modal fusion. Furthermore, by preserving pretrained ViT backbones and introducing lightweight visible material feature injection, Phy-Adapter offers a generalizable resolution that can be readily integrated with different ViT-based infrared foundation models for RGB-T perception tasks.

\begin{table*}[!h]
\centering
\caption{Comparison with state-of-the-art methods on the RGBT-Tiny dataset.
Results are evaluated using AP(\%).
The best results are highlighted in \underline{\textbf{bold}}
and the second-best results are \underline{underlined}.
$AP_{\mathrm{et}}^{\mathrm{s}}$, $AP_{\mathrm{t}}^{\mathrm{s}}$,
$AP_{\mathrm{s}}^{\mathrm{s}}$, $AP_{\mathrm{m}}^{\mathrm{s}}$,
and $AP_{\mathrm{l}}^{\mathrm{s}}$ evaluate objects with areas in
$[1^2,8^2)$, $[8^2,16^2)$, $[16^2,32^2)$, $[32^2,96^2)$,
and $[96^2,+\infty)$ pixels, respectively.}
\label{tab:rgbt_tiny_comparison}
\renewcommand{\arraystretch}{1.0}
\setlength{\tabcolsep}{4pt}

\begin{minipage}{\textwidth}
\small
\begin{tabularx}{\textwidth}{
l|
>{\centering\arraybackslash}p{1.3cm}|
*{7}{>{\centering\arraybackslash}X}
}
\toprule
\textbf{Method} & \textbf{Modality}
& $AP\uparrow$ & $AP^{50}\uparrow$
& $AP_{\mathrm{et}}^{\mathrm{s}}\uparrow$
& $AP_{\mathrm{t}}^{\mathrm{s}}\uparrow$
& $AP_{\mathrm{s}}^{\mathrm{s}}\uparrow$
& $AP_{\mathrm{m}}^{\mathrm{s}}\uparrow$
& $AP_{\mathrm{l}}^{\mathrm{s}}\uparrow$ \\
\midrule

\multicolumn{9}{c}{\textit{Universal Object Detectors}} \\
\midrule
DINO (ICLR'23) \cite{zhang2023dino} & RGB
& 34.7 & 52.4 & 27.6 & 38.6 & 52.9 & 45.1 & \underline{90.0} \\
Faster R-CNN (NeurIPS'15) \cite{ren2015faster} & IR & 29.5 & 43.0 & 21.9 & 35.2 & 45.0 & 41.4 & 80.0 \\
DINO (ICLR'23) \cite{zhang2023dino} & IR 
& 34.0 & 50.6 & 25.7 & 37.0 & 53.0 & 44.4 & 80.0 \\
DDQ (CVPR'23) \cite{zhang2023ddq} & IR
& 34.3 & 49.4 & 26.4 & 37.2 & 55.0 & 46.0 & \underline{90.0} \\
\midrule

\multicolumn{9}{c}{\textit{Unimodal Small Object Detectors}} \\
\midrule
C3Det (CVPR'22) \cite{lee2022c3det} & RGB
& 9.4 & 13.8 & 0.5 & 8.1 & 42.1 & 25.6 & 81.7 \\
QueryDet (CVPR'22)\cite{yang2022querydet} & IR & 25.1 & 39.4 & 19.3 & 31.0 & 40.1 & 21.3 & 40.0 \\
C3Det (CVPR'22) \cite{lee2022c3det} & IR
& 11.4 & 16.8 & 0.3 & 8.0 & 48.7 & 45.2 & 80.0 \\
HS-FPN (AAAI'25) \cite{shi2025hsfpn} & IR
& 35.8 & 50.5 & \underline{\textbf{40.6}} & 27.0
& \underline{58.0} & 44.8 & 85.0 \\
\midrule

\multicolumn{9}{c}{\textit{Multimodal Object Detectors}} \\
\midrule
ProbEn-early (ECCV'22) \cite{zhang2022proben}
& \multirow{7}{*}{\makebox[1.3cm][c]{RGB-IR}}
& 17.0 & 26.8 & 12.3 & 20.2 & 32.3 & 22.2 & 76.7 \\

ProbEn-middle (ECCV'22) \cite{zhang2022proben}
& & 29.3 & 41.0 & 21.8 & 35.3 & 44.1 & 37.5 & 70.0 \\

QFDet (ISPRS JPRS'23) \cite{zhang2023qfdet}
& & 33.2 & 50.3 & 24.3 & 37.5 & 50.9 & 40.6
& \underline{\textbf{100.0}} \\

CMA-Det (TIV'24) \cite{song2024cmadet}
& & 18.4 & 36.0 & 17.1 & 21.4 & 23.1 & 24.6 & 70.0 \\

RSDet (TITS'26) \cite{zhao2025removal}
& & 33.6 & 48.6 & 25.0 & 36.4 & 51.1 & 43.0
& \underline{\textbf{100.0}} \\

M$^{2}$D-LIF (ICCV'25) \cite{zhao2025rethinking}
& & \underline{38.7} & \underline{54.9} & 29.0
& \underline{\textbf{45.6}} & 56.9 & \underline{50.4}
& \underline{90.0} \\

\rowcolor{black!10} \textbf{Ours}
& & \underline{\textbf{40.2}}
& \underline{\textbf{58.5}}
& \underline{30.7}
& \underline{\textbf{45.6}}
& \underline{\textbf{61.5}}
& \underline{\textbf{57.0}}
& \underline{90.0} \\
\bottomrule
\end{tabularx}
\end{minipage}
\end{table*}

\subsection{Comparison with SOTA Methods}
\noindent\textbf{General RGB-T Object Detection.}
To evaluate the effectiveness of Phy-Adapter on general RGB-T object detection, we compare it with five RGB-only, five infrared-only, and six multimodal detection baselines. As shown in Table~\ref{tab:flir_llvip_comparison}, Phy-Adapter achieves the best performance on FLIR across all three metrics, reaching 47.6\% mAP, 84.3\% mAP$_{50}$, and 46.2\% mAP$_{75}$. Specifically, it surpasses the previous best results by 3.5, 0.4, and 6.0 percentage points, respectively. Notably, the substantial improvement in mAP$_{75}$ indicates that Phy-Adapter is particularly effective under stricter localization criteria, suggesting that physics-guided material complementation facilitates more accurate target localization. On LLVIP, which primarily contains low-light pedestrian scenes, Phy-Adapter achieves a competitive mAP of 64.7\%, matching the best reported result and outperforming the strongest unimodal baseline by 4.3 percentage points. These results demonstrate the effectiveness of our infrared-centric fusion strategy across different illumination conditions, highlighting the benefit of selectively incorporating reliable visible information to complement infrared representations.

\noindent\textbf{RGB-T Tiny Object Detection.}
We further evaluate Phy-Adapter on RGBT-Tiny against state-of-the-art universal object detectors, unimodal small-object detectors, and multimodal detection methods. As presented in Table~\ref{tab:rgbt_tiny_comparison}, Phy-Adapter achieves the best overall performance, with 40.2\% AP and 58.5\% AP$_{50}$, outperforming the strongest compared multimodal method, M$^2$D-LIF, by 1.5 and 3.6 percentage points, respectively. In particular, our method achieves 61.5\% AP$_{ss}$ and 57.0\% AP$_{ms}$, improving upon M$^2$D-LIF by 4.6 and 6.6 points, while matching the best AP$_{ets}$ of 45.6\%. Overall, Phy-Adapter achieves the best or joint-best results on five of the seven evaluation metrics, demonstrating its effectiveness across different object scales. These improvements suggest that illumination-aware reflectance extraction and selective material complementation help preserve fine-grained structural cues that are essential for detecting small objects. Together with the results on FLIR and LLVIP, these findings further validate the effectiveness and adaptability of our physics-guided RGB-T fusion framework across diverse detection scenarios.

\section{Conclusion}
In this paper, we proposed Phy-Adapter, a physics-guided infrared-centric framework for RGB-T object detection that exploits the distinct roles of physical factors to guide cross-modal fusion. Specifically, the Visible Spatial Prior (VSP) module extracts reliable reflectance features by suppressing illumination-induced interference, while the Material-Correlated Emissivity Refiner (MER) selectively complements infrared material representations with visible reflectance cues while preserving temperature-related information. Together, these modules form a lightweight adapter that effectively incorporates complementary visible information into a frozen infrared foundation model. Extensive experiments on FLIR, LLVIP, and RGBT-Tiny demonstrate the effectiveness of Phy-Adapter, particularly for tiny object detection. Our findings highlight the potential of physics-guided information flow, rather than indiscriminate feature fusion, for more discriminative and interpretable multimodal perception.

{
    \small
    \bibliographystyle{ieeenat_fullname}
    \bibliography{main}
}


\end{document}